\documentclass[10pt,twocolumn,letterpaper]{article}
\usepackage{preprint}
\usepackage{mathtools}
\usepackage{tabularx}
\usepackage{array}
\usepackage{multirow}
\usepackage{microtype}
\usepackage{tikz}

\usetikzlibrary{arrows.meta,positioning,fit,calc}
\definecolor{linkblue}{rgb}{0.21,0.49,0.74}
\definecolor{DeepPink}{rgb}{1,0.078,0.576}
\definecolor{GRAY}{rgb}{0.4, 0.4, 0.4}
\newcommand{\paper}{SpikeWAM\xspace}

\newcommand{\R}{\mathbb{R}}

\newcommand{\ind}{\mathbb{I}}

\DeclareMathOperator{\clip}{clip}
\newcolumntype{Y}{>{\raggedright\arraybackslash}X}
\newcolumntype{C}{>{\centering\arraybackslash}X}

\usepackage{amsmath}
\usepackage{amssymb}
\usepackage{amsthm}
\usepackage{booktabs}
\usepackage{graphicx}
\usepackage{xcolor}
\usepackage{colortbl}
\usepackage{xspace}
\usepackage{algorithm}
\usepackage{algpseudocode}
\usepackage[pagebackref,breaklinks,colorlinks,allcolors=DeepPink]{hyperref}
\usepackage[capitalize]{cleveref}

\usepackage[utf8]{inputenc}
\usepackage[T1]{fontenc}
\usepackage{amsfonts}
\usepackage{multirow,makecell}
\usepackage{nicefrac,microtype}
\usepackage[most]{tcolorbox}
\usepackage{pifont}
\usepackage{placeins}

\definecolor{DeepPink}{rgb}{1,0.078,0.576}
\definecolor{GRAY}{rgb}{0.4, 0.4, 0.4}
\definecolor{tsoftgreen}{RGB}{232,244,232}
\definecolor{tsoftorange}{RGB}{248,236,224}
\definecolor{tsoftcoral}{RGB}{250,225,218}
\definecolor{softgreen}{RGB}{232,244,232}
\definecolor{softorange}{RGB}{248,236,224}
\definecolor{lightgrayrow}{RGB}{245,245,245}
\definecolor{softcoral}{RGB}{252,235,228}

\definecolor{softgreen}{RGB}{232,244,232}
\definecolor{softorange}{RGB}{248,236,224}
\definecolor{softcoral}{RGB}{252,235,228}
\definecolor{lightgrayrow}{RGB}{245,245,245}

\definecolor{headergreen}{RGB}{205,235,205}
\definecolor{headerorange}{RGB}{240,215,185}
\definecolor{headercoral}{RGB}{248,210,202}
\definecolor{headergray}{RGB}{225,225,225}

\newtcolorbox{rqbox}{
  colback=blue!5,
  colframe=blue!60,
  boxrule=0pt,
  borderline west={2pt}{0pt}{blue!80}, %
  left=8pt, right=6pt, top=6pt, bottom=6pt
}
\newtcolorbox{takeawaybox}{
  colback=orange!8,
  colframe=orange!70!black,
  boxrule=0pt,
  borderline west={2pt}{0pt}{orange!85!black},
  left=8pt, right=6pt, top=6pt, bottom=6pt
}

\newtcolorbox{posbox}{
  colback=orange!6,        %
  colframe=orange!50!black,%
  boxrule=0.6pt,           %
  arc=3mm,                 %
}

\makeatletter
\newsavebox{\wamboxA}
\newsavebox{\wamboxB}
\newlength{\wampad}    %
\newlength{\wamHzero}  %
\newlength{\wamHslope} %
\newlength{\wamWA}
\newlength{\wamWB}
\newcommand{\wamtop}{\rule{0pt}{\dimexpr\ht\@arstrutbox+\wampad\relax}}
\makeatother

\newcommand{\todo}[1]{\textcolor{red}{[#1]}}

\newcommand{\figslot}[3]{\IfFileExists{fig/#1}{\includegraphics[width=#2]{fig/#1}}{\fbox{\parbox{0.92#2}{\centering\vspace{4em}\todo{#3}\vspace{4em}}}}}

\title{
\texorpdfstring{%
\raisebox{-0.36em}{%
\includegraphics[
    height=1.4em,
    trim=3pt 4.8pt 4pt 1.5pt,
    clip
]{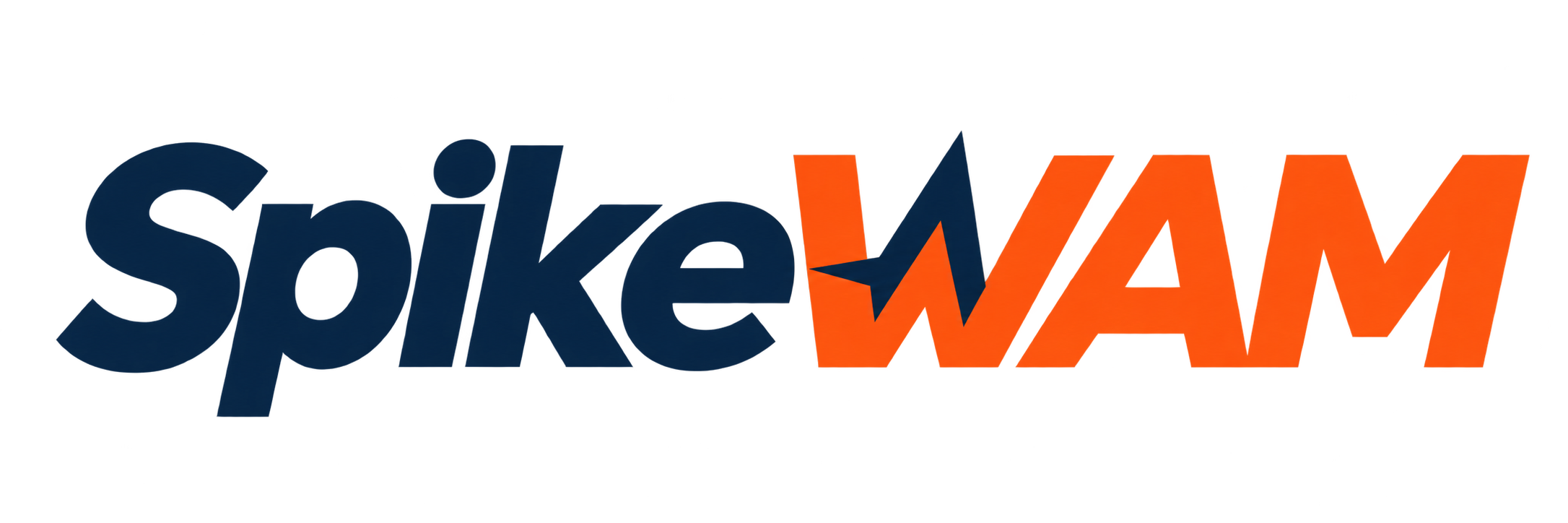}}%
}{SpikeWAM}\hspace{0.02em}: Spiking World-Action Model for Efficient Closed-Loop Planning
}

\author{
Zinan Liu$^{1,*}$ \quad
Zhaolin Men$^{1,*}$ \quad
Chengbo Yan$^{1}$ \quad
Qiutian Li$^{1}$ \\
Yawei Li$^{1}$ \quad
Cheston Tan$^{2}$ \quad
Lin Wang$^{1,\dagger}$ \\[4pt]
{\normalsize $^{1}$Nanyang Technological University \qquad $^{2}$A*STAR}
}
\makeatletter
\newcommand{\blfootnote}[1]{\begingroup\renewcommand\thefootnote{}\renewcommand\@makefntext[1]{\leftskip=1.8em\noindent##1}\footnote{#1}\addtocounter{footnote}{-1}\endgroup}
\makeatother

\begin{document}

\twocolumn[{
\renewcommand\twocolumn[1][]{#1}%
\maketitle
\captionsetup{font=small}
\begin{center}
\vspace{-20pt}
    \centering
    \vspace{-2pt}
    \includegraphics[width=0.93\textwidth]{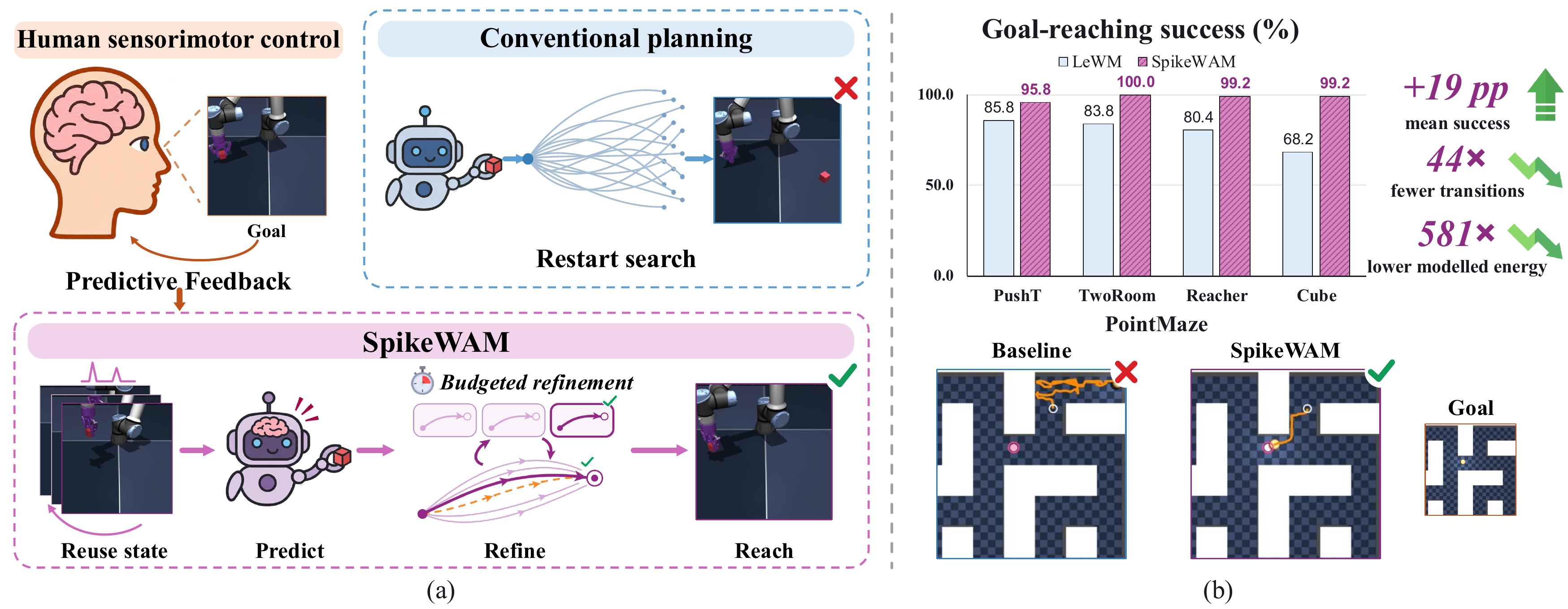}
    \vspace{-10pt}

\captionof{figure}{\textbf{(a) Highlight of SpikeWAM:} Current WAMs re-encode every observation and restart planning at every step.
Inspired by the brain's paired inverse and forward models, SpikeWAM couples a goal-conditioned inverse module that proposes actions with a spiking forward predictor that evaluates them for efficient goal-reaching under a fixed budget.
\textbf{(b)} On Dev-500, SpikeWAM raises mean goal-reaching success over LeWM by \textbf{19} points with \textbf{44$\times$} fewer imagined transitions and \textbf{581$\times$} lower modelled energy.}
\label{fig:teaser}
\end{center}
}]

\blfootnote{$^{*}$Equal contribution.\newline $^{\dagger}$Corresponding author: linwang@ntu.edu.sg}
\begin{abstract}

World-action models (WAMs) enable robots to anticipate action outcomes but typically process closed-loop feedback in independent steps. This necessitates repeated image encoding and trajectory optimization, making frequent correction computationally expensive. By contrast, biological sensorimotor control efficiently combines sensory coding with internal prediction for adaptive behavior. Inspired by this, we propose \textbf{\paper}, a novel spiking world-action model for efficient goal-reaching under tight computational budgets. Our key idea is a \textbf{coupled spiking forward-inverse architecture}, where a goal-conditioned inverse module proposes an initial action sequence and a recurrent forward predictor evaluates candidates via independent latent rollouts. To refine these proposals, we introduce Spike Population Search (SPS), which leverages first-spike sampling and comparison-driven membrane updates to reoptimize the unexecuted plan over a shrinking horizon with a constant search budget. To minimize overhead, a training-free sigma-delta conversion of the frozen visual encoder enables incremental perception by reusing computation across observations. On four LeWM goal-reaching tasks, \paper{} achieves 95.8\% to 100\% success, outperforming the default LeWM planner by \textbf{10.0 to 31.0} percentage points while reducing imagined transitions by \textbf{43.9$\times$} and modelled energy by \textbf{581$\times$} (13.4\,mJ per episode). On the multi-object OGBench-Scene, it exceeds a retrained LeWM by \textbf{8.3} points on goal-changing states at \textbf{443}$\times$ lower energy. Under a ten-step observation delay, it maintains \textbf{92.8\% to 93.6\%} success on PushT and Reacher, versus at most 9.6\% and 50.8\% without a world model.
\noindent{Project page: \href{https://empactlab.github.io/SpikeWAM/}{https://empactlab.github.io/SpikeWAM}}

\end{abstract}

\vspace{-15pt}
\section{Introduction}
\label{sec:intro}
\vspace{-3pt}

World-action models (WAMs) learn action-conditioned dynamics from images and use them to predict the outcomes of candidate actions~\cite{hafner2019planet,zhou2025dinowm,assran2025vjepa2,maes2026lewm}.
Models such as DINO-WM, V-JEPA 2, and LeWM allow a robot to optimize its actions toward a goal image entirely in latent space~\cite{zhou2025dinowm,assran2025vjepa2,maes2026lewm}.
In closed-loop control, however, these models typically process feedback in independent steps.
Every new observation is encoded from scratch, and every plan is optimized again from scratch.
LeWM, for example, evaluates 300 candidates over 30 iterations per solve and then executes 25 actions before it looks again.
Compact latent spaces and sample-efficient optimizers lower the cost of each step~\cite{maes2026lewm,pinneri2021icem,hansen2024tdmpc2}, but not its repetition, so frequent correction remains computationally expensive.

Yet successive decisions in physical interaction are far from independent: they share a visual context, a partially executed plan, and a fixed goal.
Biological sensorimotor control exploits exactly this continuity.
It codes sensory changes rather than static inputs~\cite{barlow1961possible,srinivasan1982predictive,rao1999predictive} and relies on internal forward and inverse models to predict and correct behavior~\cite{wolpert1995internal,miall1996forward}.
Spiking neural networks (SNNs) are a natural substrate for these principles, since they keep persistent membrane states and communicate through sparse events~\cite{neftci2019surrogate,zhou2023spikformer,yao2023spikedriven}.
For closed-loop planning, this suggests that \textit{an agent can accumulate sensory updates instead of re-encoding whole scenes, and refine a predicted plan instead of searching again from scratch}.

Inspired by this, we propose \textbf{\paper}, a novel spiking world-action model for efficient goal-reaching under tight computational budgets (See \cref{fig:teaser}(a)).
Our key idea is a \textbf{coupled spiking forward-inverse architecture} (\cref{sec:forwardinverse}).
At the start of each control segment, a goal-conditioned inverse module maps the current and goal latents to an initial action sequence~\cite{chi2023diffusion,hansen2024tdmpc2}.
A recurrent forward predictor then evaluates nearby candidates through independent latent rollouts, each carrying its own membrane state along its imagined trajectory.
Search therefore starts from an informed proposal and spends its budget on refining it rather than on exploring the whole action space.

To refine these proposals, we introduce \textbf{Spike Population Search (SPS)} (\cref{sec:planning}).
SPS draws nearby candidates by first-spike sampling and shifts the sampling distribution through comparison-driven membrane updates.
After each executed action block, it reoptimizes the unexecuted plan over a shrinking horizon toward the same segment endpoint, so every solve keeps a constant search budget of 100 candidate evaluations.
To minimize the overhead of observing more often, a {training-free} sigma-delta conversion of the frozen visual encoder enables incremental perception~\cite{rueckauer2017conversion,oconnor2016sigmadelta,oconnor2017temporally}.
It transmits only signed changes in activation levels, reusing computation across observations while each latent still depends only on the current frame.

Our method is superior in its \emph{efficiency}: it observes and replans every five actions instead of every 25, yet costs far less than LeWM.
On four LeWM goal-reaching tasks, SpikeWAM achieves 95.8\% to 100\% success, outperforming the default LeWM planner by \textbf{10.0 to 31.0} percentage points while reducing imagined transitions by \textbf{43.9$\times$} and modelled energy by \textbf{581$\times$}, to 13.4\,mJ per episode (see Fig.~\ref{fig:teaser}(b)).
On the multi-object OGBench-Scene, it exceeds a LeWM trained with the released code by \textbf{8.3} points on goal-changing states at \textbf{443$\times$} lower energy.
Under a ten-step observation delay, it maintains \textbf{92.8\% to 93.6\%} success on PushT and Reacher, versus at most 9.6\% and 50.8\% for action decoders without a world model.
Frequent visual feedback, in short, need not be expensive when perception and planning carry their state forward.

In summary, our main contributions are fourfold:
\textbf{(I)} We propose \paper{}, a spiking world-action model built on a coupled spiking forward-inverse architecture, in which goal-conditioned action proposals are evaluated by independent recurrent rollouts.
\textbf{(II)} We introduce SPS, which uses first-spike sampling and comparison-driven membrane updates to reoptimize the unexecuted plan over a shrinking horizon at a constant search budget.
\textbf{(III)} We design a training-free sigma-delta conversion of the frozen visual encoder that enables incremental perception across observations (\cref{sec:perception}).
\textbf{(IV)} Across six goal-reaching tasks, SpikeWAM raises mean success over LeWM while cutting modelled energy by more than two orders of magnitude, and it maintains control under delayed visual feedback.

\vspace{-7pt}
\section{Related Work}
\label{sec:related}
\vspace{-3pt}

\noindent\textbf{Latent world models for planning.}
World models learn environment dynamics for planning or policy learning~\cite{ha2018world,hafner2019planet,hafner2025dreamer}, from PETS and TD-MPC for continuous control~\cite{chua2018pets,hansen2022tdmpc,hansen2024tdmpc2} to DINO-WM, V-JEPA~2, and LeWM, which plan toward goal images in pretrained visual embeddings~\cite{zhou2025dinowm,assran2025vjepa2,maes2026lewm}.
These models make each prediction cheaper and more accurate, yet in closed loop \textit{each feedback step still re-encodes the observation and re-solves the plan from scratch}.
\paper{} instead \textit{carries perceptual and planning state across feedback steps}, so frequent correction stays cheap.

\noindent\textbf{Forward-inverse models and proposal-guided planning.}
Pairing an inverse model that proposes actions with a forward model that predicts their outcomes is a classic account of motor control~\cite{jordan1992forward,wolpert1995internal,wolpert1998mosaic,miall1996forward}, and learned forward-inverse pairs support manipulation and exploration~\cite{agrawal2016poke,pathak2017curiosity}.
Action-sequence policies such as Diffusion Policy and ACT generate temporally extended commands~\cite{chi2023diffusion,zhao2023act}, and sampling-based planners such as CEM, MPPI, and iCEM optimize action sequences through learned dynamics~\cite{williams2017mppi,pinneri2021icem}, initialized by a learned policy in POPLIN and TD-MPC2~\cite{wang2020poplin,hansen2024tdmpc2}.
Model predictive control re-solves the plan after each executed action over a receding or shrinking horizon~\cite{mayne2000mpc}, but learned visual planners \textit{re-solve a full receding horizon from each new proposal, so every solve rolls out to the same depth}.
\paper{} couples spiking forward-inverse models, and its Spike Population Search (SPS) reoptimizes only the unexecuted plan toward a fixed segment endpoint, so \textit{the rollout depth shrinks at a constant candidate budget}.

\begin{figure*}[t]
    \centering
    \includegraphics[width=\textwidth]{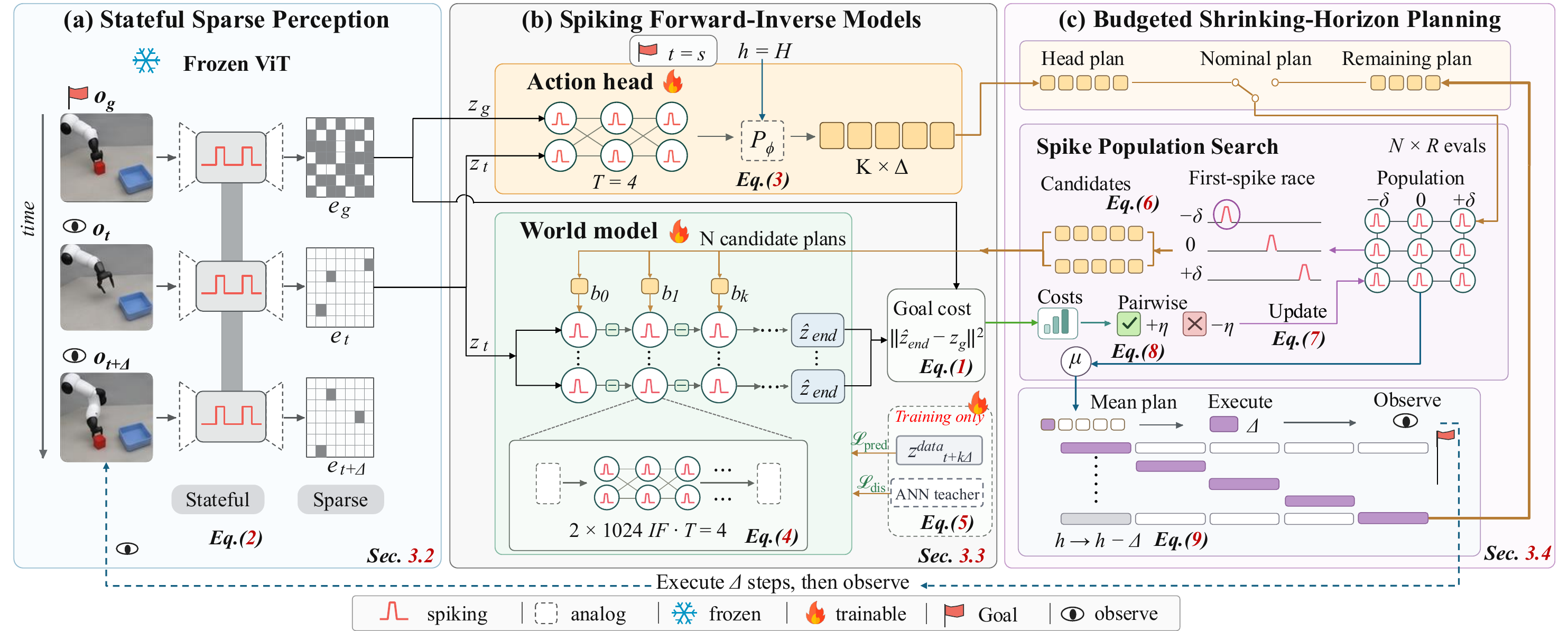}
    \vspace{-18pt}
    \caption{\textbf{Overview of \paper{}.}
    \textbf{(a) Stateful Sparse Perception:} a frozen sigma-delta ViT encodes the goal $o_g$ once and keeps its state, so each later observation transmits only sparse level changes $e_t$.
    \textbf{(b) Spiking Forward-Inverse Models:} at each segment start $t=s$, the action head (inverse model) proposes $K$ action blocks, and the world model (forward model) rolls out $N$ candidate plans and scores each by its terminal goal cost.
    \textbf{(c) Budgeted Shrinking-Horizon Planning:} Spike Population Search (SPS) samples candidates around the nominal plan by a first-spike race, updates its neuron population by pairwise cost comparisons, and outputs the mean plan within $N\times R$ evaluations.
    The controller executes $\Delta$ actions, observes again (dashed loop), and refines the remaining plan toward the same segment endpoint.}
    \label{fig:architecture}
    \vspace{-10pt}
\end{figure*}

\noindent\textbf{Spiking neural networks and embodied AI.}
ANN-to-SNN conversion~\cite{rueckauer2017conversion,li2021calibration} and surrogate-gradient learning~\cite{neftci2019surrogate} bring deep networks to spiking computation, including spiking Transformers such as~\cite{zhou2023spikformer,yao2023spikedriven}, and sigma-delta and delta networks exploit temporal redundancy by transmitting only activation changes~\cite{oconnor2016sigmadelta,oconnor2017temporally,neil2017delta}.
In control, spiking actor networks have been trained for continuous control~\cite{tang2020popsan}, and recent spiking vision-language-action (VLA) models were also proposed. SpikeVLA combines a vision encoder, a spiking language model, and a reinforcement-learned actor for navigation~\cite{spikevla2026}, Spike-driven VLA trains a compact spiking manipulation policy~\cite{spikedrivenvla2026}, and NeuroVLA adds a spiking controller to a vision-language backbone~\cite{neurovla2026}.
All are \textit{reactive policies}; to our knowledge, none predicts the outcomes of candidate plans with a world model.
\paper{} is instead a spiking \textit{world-action model} whose spikes drive the imagined rollouts used for planning, with a stateful encoder that reuses computation across observations and independent recurrent states that keep alternative futures isolated.

\noindent\textbf{Stochastic spiking and distribution-based search.}
Stochastic spiking neurons can sample from probability distributions~\cite{buesing2011sampling}, and first-spike timing carries information in visual processing and temporal-coding networks~\cite{thorpe1996speed,mostafa2018temporal}.
Distribution-based optimizers, such as CEM and CMA-ES, adapt a sampling distribution toward best candidates~\cite{hansen2001cmaes,pinneri2021icem}. Also, SPS unites these ideas: for each action coordinate, the first of a small population of stochastic spiking neurons to fire selects the offset, and candidate comparisons update their membrane potentials. So,\textit{the membrane potentials themselves represent the search distribution}.

\vspace{-5pt}
\begin{tcolorbox}[colback=green!5,colframe=green!5,boxrule=0pt,arc=0pt,left=3pt,right=3pt,top=3pt,bottom=3pt,width=\linewidth,breakable,enhanced]
\noindent\textbf{Position of our work.} \paper{} brings spiking computation into the predictive planning loop itself: stateful perception, forward-inverse prediction, and shrinking-horizon search at a constant budget.
\end{tcolorbox}

\vspace{-13pt}
\section{The Proposed \paper{} Framework}
\label{sec:method}
\vspace{-3pt}
\subsection{Preliminaries and Overview}
\label{sec:overview}

\noindent\textbf{Problem formulation.}
Given an observation image $o_t$ and a goal image $o_g$, \paper{} selects actions that move the latent of the observation toward that of the goal.
A calibrated visual encoder $E_q$ maps both images into a shared space, $z_t=E_q(o_t)$ and $z_g=E_q(o_g)$ with $z_t,z_g\in\R^{D_z}$ and $D_z=192$.
Control proceeds in segments of $H=25$ environment steps, and the controller observes and replans every $\Delta=5$ steps, so each segment begins with $K=H/\Delta=5$ action blocks.
At observation time $t$, $h$ steps remain in the segment.
For a candidate sequence $A\in\R^{h\times d_a}$, with action dimension $d_a$, the forward model (\cref{sec:forwardinverse}) predicts the terminal latent $\hat z_{\rm end}(A)$ after the remaining $K_t=h/\Delta$ blocks, and the planner minimizes its distance to the goal:
\begingroup\small\setlength{\abovedisplayskip}{4pt}\setlength{\belowdisplayskip}{4pt}
\begin{equation}
    J_t(A) = \|\hat z_{\rm end}(A)-z_g\|_2^2,
    \qquad
    A_t^\star \in \textstyle\arg\min_{A} J_t(A).
\label{eq:goalcost}
\end{equation}
\endgroup
Each planning call has a fixed budget of $N\times R=100$ candidate evaluations ($N=20$ candidates in each of $R=5$ rounds).
Throughout, $t$ denotes environment time, $k$ imagined action blocks, and $\tau$ internal spike steps.

\noindent\textbf{Overview.}
A conventional world-action model typically solves \cref{eq:goalcost} anew at every feedback step: it encodes the image from scratch and searches the full horizon from an uninformed sampling distribution.
Our key idea is a \textbf{coupled spiking forward-inverse architecture}: a goal-conditioned inverse model proposes a plan, and a recurrent forward model evaluates candidates near it, so search only refines the proposal instead of starting from scratch.
\Cref{fig:architecture} follows the data flow from left to right.
\textbf{Stateful Sparse Perception} (\cref{sec:state}) encodes each new observation incrementally with a training-free sigma-delta encoder.
\textbf{Spiking Forward-Inverse Models} (\cref{sec:forwardinverse}) realize the key idea.
\textbf{Budgeted Shrinking-Horizon Planning} (\cref{sec:planning}) refines the plan with Spike Population Search (SPS), executes $\Delta$ actions, observes again, and reoptimizes only the remaining actions.

\vspace{-5pt}
\subsection{Stateful Sparse Perception}
\label{sec:state}
\label{sec:perception}

\noindent\textbf{Insight.}
\textit{Consecutive observations differ only slightly, so encoding them from scratch repeats most of the work.}
We therefore express the frozen LeWM encoder~\cite{maes2026lewm} in sigma-delta form~\cite{oconnor2016sigmadelta,oconnor2017temporally} (\cref{fig:architecture}(a)), which transmits only changes in activation levels and keeps the accumulated state needed to reconstruct its current output.

\noindent\textbf{Training-free encoder conversion.}
We leave the pretrained weights untouched and calibrate activation scales on training images, following standard post-training quantization.
Quantizers sit at the LayerNorm outputs, at the attention queries, keys, values, probabilities, and context, and at the MLP hidden activations.
All of them use five bits, except the attention probabilities, which get four extra bits because their values fall on a finer scale.
The patch embedding, the final normalization, and the latent projection stay continuous, since they serve as the input and readout interfaces.
Given an activation $x_t$ and a calibrated step size $\gamma$, each quantizer outputs the integer level $L_t=\clip(\operatorname{round}(x_t/\gamma),L_{\min},L_{\max})$, which represents the value $\gamma L_t$.
Step sizes and clipping bounds are calibrated separately for each channel and activation group.
Between two consecutive observations $t^-$ and $t$, a layer sends only the signed spike count $e_t=L_t-L_{t^-}$, and the next linear layer updates its accumulator as
\begingroup\small\setlength{\abovedisplayskip}{4pt}\setlength{\belowdisplayskip}{4pt}
\begin{equation}
    y_t=y_{t^-}+W(\gamma\odot e_t),
\label{eq:sdupdate}
\end{equation}
\endgroup
with the bias added at initialization.
A product of two activations, as in attention, uses the incremental identity $X_tY_t-X_{t^-}Y_{t^-}=(X_t-X_{t^-})Y_{t^-}+X_t(Y_t-Y_{t^-})$, and nonlinearities act on accumulated values before the next quantization.

\noindent\textbf{State reuse across observations.}
The encoder first processes the goal image from an empty state, producing dense events $e_g$, and then keeps its state for the rest of the episode, including across segments.
Each new observation thus enters as a change from the previous one, with sparse events $e_t$.
Once a change has propagated through a layer, the accumulated values equal those of the quantized encoder applied directly to the current image, so $z_t=E_q(o_t)$ depends only on the current observation and the retained state only makes computing it cheaper.
Our experiments therefore compute $z_t$ with the quantized encoder and count synaptic operations as $\sum|e_t|$ weighted by fan-out.

\subsection{Spiking Forward-Inverse Models}
\label{sec:forwardinverse}

\noindent\textbf{Insight.}
\textit{Sampling-based search converges quickly when it starts near a good solution.}
An inverse model supplies this starting point, and a forward model predicts which nearby variations bring the agent closer to the goal.
Both are spiking networks with $T=4$ internal spike steps (\cref{fig:architecture}(b)).

\noindent\textbf{Inverse model: goal-conditioned action proposal.}
At each segment start $t=s$, a spiking action head $P_\phi$ maps the current and goal latents to an initial plan of $K$ blocks,
\begingroup\small\setlength{\abovedisplayskip}{4pt}\setlength{\belowdisplayskip}{4pt}
\begin{equation}
    A^0=P_\phi(z_t,z_g,h=H)\in\R^{H\times d_a}.
\label{eq:proposal}
\end{equation}
\endgroup
The head has three hidden spiking layers of width 512, whose state is reset at each call, and a continuous readout decodes the final-layer firing rate over $T$ steps into a deterministic action sequence.
A sinusoidal embedding of $h$ modulates this readout through feature-wise scale and shift (FiLM~\cite{perez2018film}), conditioning the proposal on the temporal distance to the goal.
We train the head by mean-squared action regression on tuples $(z_t,z_{t+h},h,A^{\rm data})$ from training trajectories, where $h$ ranges from 25 to 50 steps when the trajectory is long enough and $A^{\rm data}$ always contains the next 25 normalized actions.
At inference, the head receives $h=H=25$.

\noindent\textbf{Forward model: recurrent prediction of candidate futures.}
The forward model (the world model in \cref{fig:architecture}(b)) divides each candidate plan into blocks $b_k\in\R^{\Delta d_a}$ of $\Delta$ actions and updates its predicted latent and recurrent neural state block by block, $(\hat z_{k+1},m_{k+1})=F_\theta(\hat z_k,b_k,m_k,T)$.
Each rollout starts from $\hat z_0=z_t$ and $m_0=I_\theta(z_t)$, where $I_\theta$ maps the normalized observation latent to initial membrane potentials, with all spikes at zero.
The model has two recurrent layers of 1,024 integrate-and-fire (IF) neurons, whose membrane potential, spike, and reset by subtraction at layer $\ell$ and spike step $\tau$ are
\begingroup\small\setlength{\abovedisplayskip}{4pt}\setlength{\belowdisplayskip}{4pt}
\begin{equation}
\begin{aligned}
    v_{k,\tau}^{\ell}&=u_{k,\tau-1}^{\ell}+i_{k,\tau}^{\ell},
    \quad
    s_{k,\tau}^{\ell}=\ind[v_{k,\tau}^{\ell}\geq\vartheta],\\
    u_{k,\tau}^{\ell}&=\clip(v_{k,\tau}^{\ell}-\vartheta s_{k,\tau}^{\ell},-\vartheta,\vartheta),
\end{aligned}
\label{eq:if}
\end{equation}
\endgroup
with firing threshold $\vartheta$.
The input current $i_{k,\tau}^{\ell}$ sums two terms: a feedforward term (the block-conditioned input for the first layer and the spikes of the layer below for the second) and the recurrent spikes from the previous step.
A continuous readout decodes the firing rate of the final layer into a residual in normalized latent coordinates, which is rescaled and added to $\hat z_k$.
Membrane potentials and recurrent spikes carry across imagined blocks, so temporal information accumulates within a rollout, which ends with $\hat z_{\rm end}=\hat z_{K_t}$ for the goal cost in \cref{eq:goalcost}.
All $N$ candidates start from the same observed $z_t$ but keep independent copies of their recurrent state, so alternative futures never interact.

\noindent\textbf{Learning predictive dynamics.}
During training only, we fit the forward model on latent trajectories from the frozen encoder with $\mathcal L_{\rm dyn}=\mathcal L_{\rm pred}+\mathcal L_{\rm dis}$:
\begingroup\small\setlength{\abovedisplayskip}{4pt}\setlength{\belowdisplayskip}{4pt}
\begin{equation}
\begin{aligned}
    \mathcal L_{\rm pred}&=\tfrac{1}{KD_z}\,\mathbb E\textstyle\sum_{k=1}^{K}\|\hat z_k-z^{\rm data}_{t+k\Delta}\|_2^2,\\
    \mathcal L_{\rm dis}&=\tfrac{1}{KD_z}\,\mathbb E\textstyle\sum_{k=1}^{K}\|\hat z_k(\tilde A)-z_k^{\rm teacher}(\tilde A)\|_2^2.
\end{aligned}
\label{eq:dynloss}
\end{equation}
\endgroup
The prediction term matches encoded future observations.
The distillation term matches a continuous (ANN) recurrent teacher on perturbed action sequences $\tilde A$, which mix Gaussian sequences with noisy trajectory actions, exposing the forward model to the off-trajectory alternatives it will meet during search.
Both learned models use surrogate-gradient training~\cite{neftci2019surrogate}, while the visual encoder stays frozen.

\begin{figure*}[t!]
    \centering
    \includegraphics[width=\textwidth]{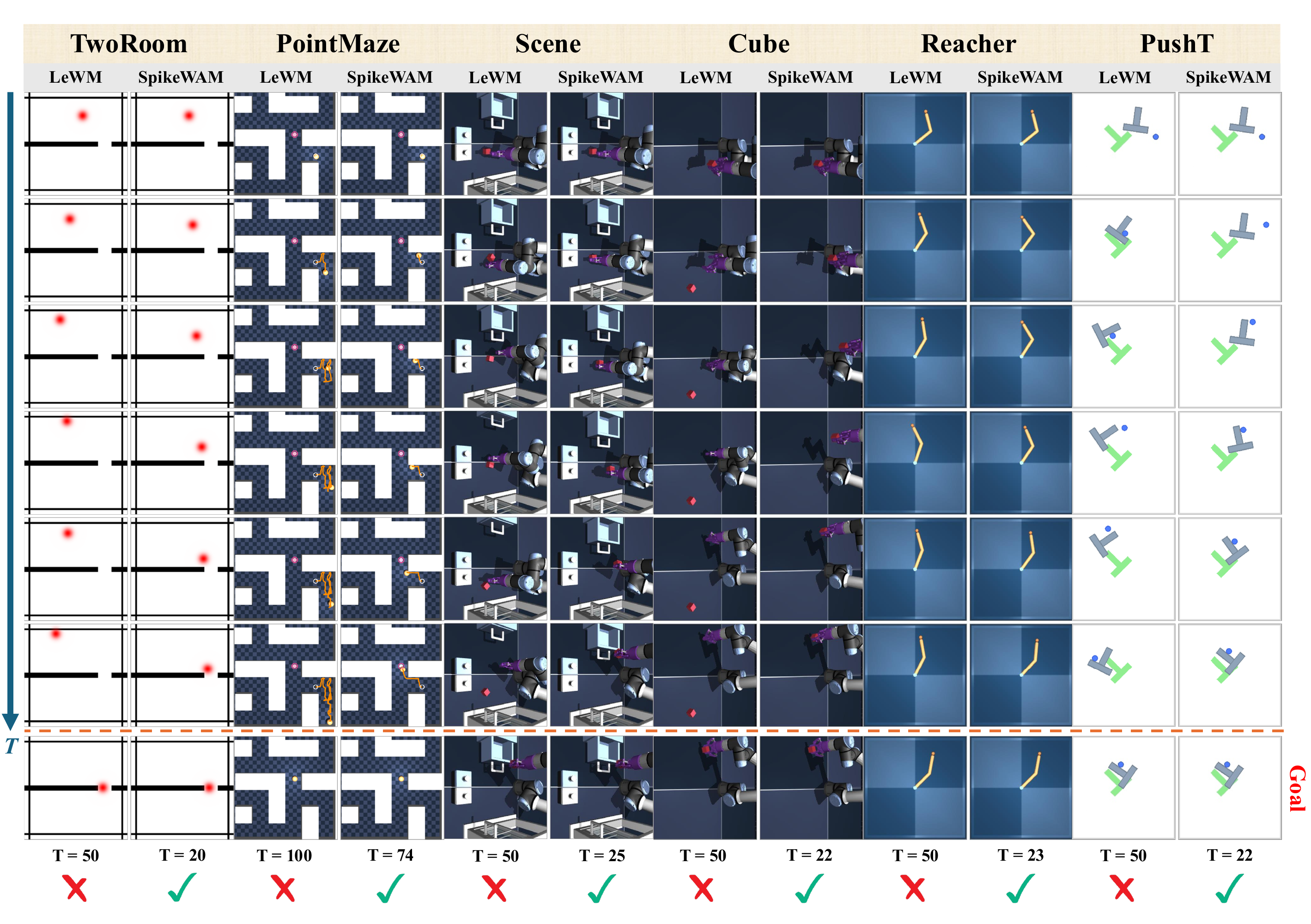}
    \vspace{-18pt}
    \caption{\textbf{Budgeted visual goal-reaching with \paper{}.} Paired columns compare LeWM and \paper{} across six tasks. Trajectories progress from top to bottom, with goal states below the dashed line. $T$ is the number of executed steps.}
    \vspace{-10pt}
    \label{fig:qualitative}
\end{figure*}

\subsection{Budgeted Shrinking-Horizon Planning}
\label{sec:planning}

\noindent\textbf{Insight.}
\textit{After each executed block, fewer actions remain to be planned, so the search should cover only those actions.}
As in shrinking-horizon model predictive control, we refine only the unexecuted plan toward the same segment endpoint, keeping the candidate budget constant while the rollout depth decreases (\cref{fig:architecture}(c)).
Within each planning call, SPS represents a local search distribution with stochastic spiking neurons and shifts it toward better candidates, following distribution-based optimization~\cite{baluja1994pbil,pinneri2021icem}.

\noindent\textbf{First-spike candidate generation.}
Each call searches around a flattened plan $c\in\R^{h d_a}$. At a segment start this is the head plan $A^0$, and in later calls it is the unexecuted part of the plan from the previous call (\cref{fig:architecture}(c), top).
For a search radius $\delta$, we represent each action coordinate $d$ with a population of three stochastic spiking neurons, where neuron $q\in\{-1,0,+1\}$ encodes the offset $q\delta$.
A neuron with membrane potential $v_{d,q}$ draws an exponential waiting time with rate $\exp(v_{d,q})$. The first neuron to spike sets the offset for its coordinate.
The exponential-race identity~\cite{maddison2016poisson}, which is equivalent to the Gumbel-max trick, means that this selection follows a softmax over the three membrane potentials of each coordinate:
\begingroup\small\setlength{\abovedisplayskip}{4pt}\setlength{\belowdisplayskip}{4pt}
\begin{equation}
    p_{d,q}=\exp(v_{d,q})\big/\textstyle\sum_{q'}\exp(v_{d,q'}),
    \quad
    A_d^{(i)}=c_d+\delta q_d^{(i)},
\label{eq:race}
\end{equation}
\endgroup
where $q_d^{(i)}$ denotes the offset that candidate $i$ selects for coordinate $d$.
Each round draws $N$ candidates and scores them with \cref{eq:goalcost}. The nominal plan $c$ is the first candidate of the first round.

\noindent\textbf{Comparison-driven population updates.}
Candidates are ranked by cost and paired best with worst, second-best with second-worst, and so on.
For the set $\mathcal P_r$ of winner-loser pairs with unequal costs in round $r$, each neuron receives the number of winners minus that of losers choosing its offset:
\begingroup\small\setlength{\abovedisplayskip}{4pt}\setlength{\belowdisplayskip}{4pt}
\begin{equation}
\begin{aligned}
    g_{d,q}^{(r)}&=\textstyle\sum_{(w,l)\in\mathcal P_r}\big(\ind[q_d^{(w)}=q]-\ind[q_d^{(l)}=q]\big),\\
    v_{d,q}&\leftarrow\clip(v_{d,q}+\eta g_{d,q}^{(r)},-v_{\max},v_{\max}),
\end{aligned}
\label{eq:population}
\end{equation}
\endgroup
with $\eta=0.25$ and $v_{\max}=1.5$.
Offsets chosen more often by winners than by losers thus become more likely in the next round.
After $R$ rounds, the expected offset under the final distribution gives the mean plan
\begingroup\small\setlength{\abovedisplayskip}{4pt}\setlength{\belowdisplayskip}{4pt}
\begin{equation}
    \mu_d=c_d+\delta\textstyle\sum_{q\in\{-1,0,+1\}}q\,p_{d,q},
\label{eq:meanplan}
\end{equation}
\endgroup
whose first $\Delta$ actions are executed.
Computing $\mu$ needs no further world-model evaluation, so each call stays within its $N\times R$ budget.

\noindent\textbf{Closed-loop refinement of the remaining plan.}
After each executed block, the controller re-observes and keeps the unexecuted part of $\mu$ as the next nominal plan.
At update $j\in\{0,\ldots,K-1\}$ of a segment starting at $s$,
\begingroup\small\setlength{\abovedisplayskip}{4pt}\setlength{\belowdisplayskip}{4pt}
\begin{equation}
    t=s+j\Delta,
    \quad h_j=H-j\Delta,
    \quad \delta_j=0.4\times0.7^j.
\label{eq:shrinking}
\end{equation}
\endgroup
Each call resets the search membranes ($v_{d,q}=0$) and covers only the remaining $K_t=h_j/\Delta$ blocks.
The reused plan warm-starts the search~\cite{pinneri2021icem}, the shrinking horizon anchors terminal cost at $s+H$, and the contracting radius narrows refinement toward it.
Each new segment restarts from a fresh inverse-model proposal with $\delta_0=0.4$, though the encoder keeps its state.
Under the 50-step limit, segments start at $s=0$ and, if needed, $s=25$.
\providecommand{\wamnum}[1]{#1}
\providecommand{\wampospp}[1]{{\scriptsize\textcolor{green!40!black}{(+#1\,pp)}}}
\providecommand{\wamnegpp}[1]{{\scriptsize\textcolor{red!75!black}{(-#1\,pp)}}}
\providecommand{\wamratio}[1]{{\scriptsize\textcolor{green!40!black}{(#1$\times$)}}}
\providecommand{\wamrationeg}[1]{{\scriptsize\textcolor{red!75!black}{(#1$\times$)}}}
\providecommand{\wamyes}{\ding{51}}
\providecommand{\wamno}{\textcolor{black!35}{\ding{55}}}

\vspace{-8pt}
\section{Experiments and Evaluation}
\label{sec:experiments}
\vspace{-3pt}
\subsection{Setup and Protocol}

\noindent\textbf{Tasks and panels.}
We evaluate six goal-reaching tasks. Four are LeWM tasks~\cite{maes2026lewm}: PushT and Reacher (continuous control), OGBench-Cube (manipulation), and TwoRoom (navigation). We add OGBench-Scene~\cite{park2025ogbench} (manipulation) and PointMaze-Large (navigation).
In LeWM tasks, each episode starts 25 steps before its goal image and allows at most 50 steps.
Scene follows the same protocol, whereas PointMaze-Large has longer episodes and its own state lists and configuration.
We report \textit{Dev-500} (500 states per task, also used for configuration selection) and \textit{Official-50} (50 states per task, LeWM protocol).
We exclude all evaluation states from our training, validation, and calibration.

\noindent\textbf{Baselines and cost.}
All controllers share states, goals, and step limits. We group them into world-model planners (WM) and world-action models (WA) in \cref{tab:wam_main}.
Superscripts mark third-party retrains ($^{\rm R}$), the authors' seed-0 weights ($^{\rm s0}$), models we trained with the authors' code ($^{\rm T}$), planners run on our Scene LeWM ($^{\rm W}$), and parameter upper bounds ($^\dagger$).
LeWM solves with CEM (300 candidates, 30 iterations) every 25 actions, whereas \paper{} replans every 5 actions with 100 evaluations, so the comparison includes feedback frequency.
Per episode of the four LeWM tasks, we count visual encodings and imagined transitions, estimate energy with a 45\,nm model (4.6\,pJ per multiply-accumulate, 0.9\,pJ per spike-triggered accumulation), and measure GPU time on an RTX~5090 at batch size one.

\vspace{-3pt}
\subsection{Results and Discussion}
\label{sec:result}
\vspace{-3pt}
\noindent In this section, we organize the evaluation around three experimental questions (EQs), as follows:
\begin{tcolorbox}[colback=cyan!5, colframe=cyan!5, boxrule=0pt, arc=1pt, left=3pt, right=3pt, top=2pt, bottom=2pt, width=\linewidth]
\noindent\textbf{EQ-1:} How does \paper{} trade goal-reaching success against inference cost?\par
\noindent\textbf{EQ-2:} Can forward prediction sustain control under delayed visual feedback?\par
\noindent\textbf{EQ-3:} How does each module (\cref{fig:architecture}) contribute?
\end{tcolorbox}

\begin{table*}[t!]
\centering
\vspace{-3pt}
\small
\setlength{\tabcolsep}{4pt}
\renewcommand{\arraystretch}{1.12}
\caption{\textbf{Goal-reaching success and inference cost across Continuous Control, Manipulation, and Navigation tasks.} We report success rates, visual encodings, imagined transitions, modelled energy, and runtime. Annotations indicate success differences and cost ratios relative to LeWM, while \textbf{best} and \underline{second} are marked per column within each panel. Mean superscripts give the number of tasks when below six.}
\vspace{-6pt}
\label{tab:wam_main}
\resizebox{\textwidth}{!}{%
\begin{tabular}{clcc*{6}{c}c|*{4}{c}}
\toprule
\multirow{3}{*}{\textbf{Panel}} & \multirow{3}{*}{\textbf{Method}} & \multirow{3}{*}{\textbf{Type}} & \multirow{3}{*}{\shortstack{\textbf{Params.}\\\textbf{(M)}}}
& \multicolumn{7}{c|}{\textbf{Success (\%) $\uparrow$}} & \multicolumn{4}{c}{\textbf{Cost per Episode $\downarrow$}} \\
\cmidrule(lr){5-11}\cmidrule(l){12-15}
& & & & \multicolumn{2}{c}{\textbf{Continuous Control}} & \multicolumn{2}{c}{\textbf{Manipulation}} & \multicolumn{2}{c}{\textbf{Navigation}}
& \multirow{2}{*}{\shortstack{\textbf{Mean}\\\textbf{(6 tasks)}}}
& \multirow{2}{*}{\shortstack{\textbf{Visual}\\\textbf{enc.}}} & \multirow{2}{*}{\shortstack{\textbf{Trans.}\\\textbf{($\times10^3$)}}}
& \multirow{2}{*}{\shortstack{\textbf{Energy}\\\textbf{(mJ)}}} & \multirow{2}{*}{\shortstack{\textbf{Time}\\\textbf{(ms)}}} \\
\cmidrule(lr){5-6}\cmidrule(lr){7-8}\cmidrule(lr){9-10}
& & & & \textbf{PushT} & \textbf{Reacher} & \textbf{Cube} & \textbf{Scene} & \textbf{TwoRoom} & \textbf{PM-Large} & & & & & \\
\midrule
 & Random & \textendash{} & 0 & 2.8 & 13.0 & 48.8 & 47.6 & 23.0 & 7.4 & 23.77 & \textendash{} & \textendash{} & \textendash{} & \textendash{} \\
\cmidrule(l){2-15}
 & LeWM~\cite{maes2026lewm} & WM & 18.03 & 85.8 & 80.4 & 68.2 & 64.8$^{\rm T}$ & 83.8 & 27.0 & 68.33 & 2.7 & 60.3 & 7,769.5 & 530.2 \\
 & PLDM\textsuperscript{R}~\cite{sobal2025pldm} & WM & 18.03 & 68.8 & 69.6 & 67.2 & 63.4$^{\rm T}$ & 96.4 & 20.8$^{\rm T}$ & 64.37 & \textendash{} & \textendash{} & 3,932.1 & 800.4 \\
 & Sub-JEPA~\cite{survey260509241} & WM & 18.03 & 93.4 & 85.4 & 76.0 & 62.4$^{\rm T}$ & 91.4 & 66.4$^{\rm T}$ & \underline{79.17} & \textendash{} & \textendash{} & 7,959.9 & 751.4 \\
 & Fast-LeWM~\cite{gao2026fastlewm} & WM & 17.91 & 90.4 & 82.2 & 75.6 & \textendash{} & 89.6 & 27.0$^{\rm T}$ & 72.96$^{\rm 5}$ & \textendash{} & \textendash{} & 1,581.2 & 413.9 \\
 & SMWM\textsuperscript{s0}~\cite{survey260620104} & WM & 18.03 & 84.4 & 68.2 & 84.4 & 50.0$^{\rm T}$ & 89.4 & 6.6$^{\rm T}$ & 63.83 & \textendash{} & \textendash{} & 3,691.8 & 697.9 \\
 & Delta-JEPA\textsuperscript{R}~\cite{survey260631232} & WM & 18.03 & 92.8 & 83.0 & 82.8 & \textendash{} & \underline{99.8} & \textendash{} & 89.60$^{\rm 4}$ & \textendash{} & \textendash{} & 7,122.2 & 506.2 \\
 & Qantara (CEM)~\cite{survey260704978} & WM & 21.54 & 88.0 & 77.6 & 91.0 & \textendash{} & 99.6 & 43.0$^{\rm T}$ & 79.84$^{\rm 5}$ & \textendash{} & \textendash{} & 21,792.0 & 1,164.6 \\
 & LeWM+TEMPO~\cite{survey261004988} & WM & 18.17 & 84.2 & 97.6 & 74.4 & 62.8$^{\rm W}$ & 96.2 & 17.8 & 72.17 & \textendash{} & \textendash{} & 8,214.4 & 1,142.0 \\
 & SA+IDM~\cite{survey260903565} & WM & 18.03 & \underline{93.8} & 81.6 & 83.2 & 60.2$^{\rm T}$ & \textbf{100.0} & 6.8$^{\rm T}$ & 70.93 & \textendash{} & \textendash{} & 7,596.5 & 688.9 \\
 & Sigma-LeWM~\cite{survey261112732} & WM & 18.03 & 93.0 & 81.6 & 84.6 & 67.0 & 93.0 & \textendash{} & 83.84$^{\rm 5}$ & \textendash{} & \textendash{} & 7,134.1 & 489.0 \\
 & Dual-WM~\cite{survey260937644} & WM & 31.64 & 79.6 & \underline{98.8} & 69.4 & 53.6$^{\rm T}$ & 97.4 & \textendash{} & 79.76$^{\rm 5}$ & \textendash{} & \textendash{} & 38,395.5 & 2,482.3 \\
\cmidrule(l){2-15}
 & INTACT Direct~\cite{survey260726056} & WA & 20.95$^\dagger$ & 86.4 & \underline{98.8} & \textbf{100.0} & \textbf{70.8}$^{\rm T}$ & 97.6 & 11.2$^{\rm T}$ & 77.47 & \textendash{} & \textendash{} & \underline{19.2} & \textbf{54.2} \\
 & PRISM-MPPI (MLP)~\cite{wang2026prism} & WA & 18.55 & 76.6 & 61.2 & 82.8 & 68.6$^{\rm W}$ & 82.2 & \textbf{81.4} & 75.47 & \textendash{} & \textendash{} & 2,584.3 & 931.0 \\
\rowcolor{orange!5}
\cellcolor{white}\multirow{-15}{*}{\rotatebox{90}{Dev-500}} & \textbf{\paper{} {\footnotesize (Ours)}} & WA & 11.81 & \shortstack{\textbf{95.8}\\\wampospp{10.0}} & \shortstack{\textbf{99.2}\\\wampospp{18.8}} & \shortstack{\underline{99.2}\\\wampospp{31.0}} & \shortstack{\underline{69.8}\\\wampospp{5.0}} & \shortstack{\textbf{100.0}\\\wampospp{16.2}} & \shortstack{\underline{80.8}\\\wampospp{53.8}} & \shortstack{\textbf{90.80}\\\wampospp{22.5}} & 5.2 & \shortstack{\textbf{1.37}\\\wamratio{43.9}} & \shortstack{\textbf{13.4}\\\wamratio{581}} & \underline{411.1} \\
\midrule
 & Random & \textendash{} & 0 & 0.0 & 14.0 & 48.0 & 62.0 & 32.0 & 10.0 & 27.67 & \textendash{} & \textendash{} & \textendash{} & \textendash{} \\
\cmidrule(l){2-15}
 & LeWM~\cite{maes2026lewm} & WM & 18.03 & 94.0 & 78.0 & 68.0 & 72.0$^{\rm T}$ & 86.0 & 24.0 & 70.33 & 2.7 & 60.1 & 7,746.3 & 530.2 \\
 & DINO-WM\textsuperscript{R}~\cite{zhou2025dinowm} & WM & 42.18 & 80.0 & 70.0 & 78.0 & \textendash{} & \textbf{100.0} & \textendash{} & 82.00$^{\rm 4}$ & \textendash{} & \textendash{} & 3.25M & 58,042.5 \\
 & PLDM\textsuperscript{R}~\cite{sobal2025pldm} & WM & 18.03 & 76.0 & 68.0 & 70.0 & 70.0$^{\rm T}$ & \textbf{100.0} & 28.0$^{\rm T}$ & 68.67 & \textendash{} & \textendash{} & 3,893.0 & 800.4 \\
 & Sub-JEPA~\cite{survey260509241} & WM & 18.03 & 90.0 & 80.0 & 76.0 & 72.0$^{\rm T}$ & 94.0 & 70.0$^{\rm T}$ & \underline{80.33} & \textendash{} & \textendash{} & 8,184.2 & 751.4 \\
 & Fast-LeWM~\cite{gao2026fastlewm} & WM & 17.91 & \underline{96.0} & 86.0 & 76.0 & \textendash{} & 90.0 & 22.0$^{\rm T}$ & 74.00$^{\rm 5}$ & \textendash{} & \textendash{} & 1,572.5 & 413.9 \\
 & SMWM\textsuperscript{s0}~\cite{survey260620104} & WM & 18.03 & 90.0 & 72.0 & 84.0 & 58.0$^{\rm T}$ & 94.0 & 8.0$^{\rm T}$ & 67.67 & \textendash{} & \textendash{} & 3,675.9 & 697.9 \\
 & Delta-JEPA\textsuperscript{R}~\cite{survey260631232} & WM & 18.03 & \textbf{100.0} & 86.0 & 82.0 & \textendash{} & \textbf{100.0} & \textendash{} & 92.00$^{\rm 4}$ & \textendash{} & \textendash{} & 7,040.1 & 506.2 \\
 & Qantara (CEM)~\cite{survey260704978} & WM & 21.54 & 88.0 & 76.0 & \underline{98.0} & \textendash{} & \textbf{100.0} & 42.0$^{\rm T}$ & 80.80$^{\rm 5}$ & \textendash{} & \textendash{} & 21,765.2 & 1,164.6 \\
 & LeWM+TEMPO~\cite{survey261004988} & WM & 18.17 & 94.0 & 90.0 & 72.0 & \textbf{80.0}$^{\rm W}$ & \underline{98.0} & 12.0 & 74.33 & \textendash{} & \textendash{} & 8,309.0 & 1,142.0 \\
 & SA+IDM~\cite{survey260903565} & WM & 18.03 & 92.0 & 86.0 & 88.0 & 62.0$^{\rm T}$ & \textbf{100.0} & 10.0$^{\rm T}$ & 73.00 & \textendash{} & \textendash{} & 7,520.6 & 688.9 \\
 & Sigma-LeWM~\cite{survey261112732} & WM & 18.03 & 92.0 & 84.0 & 88.0 & 74.0 & 92.0 & \textendash{} & 86.00$^{\rm 5}$ & \textendash{} & \textendash{} & 7,166.0 & 489.0 \\
 & Dual-WM~\cite{survey260937644} & WM & 31.64 & 70.0 & \textbf{100.0} & 78.0 & 64.0$^{\rm T}$ & \underline{98.0} & \textendash{} & 82.00$^{\rm 5}$ & \textendash{} & \textendash{} & 37,018.4 & 2,482.3 \\
\cmidrule(l){2-15}
 & INTACT Direct~\cite{survey260726056} & WA & 20.95$^\dagger$ & 82.0 & \textbf{100.0} & \textbf{100.0} & \underline{78.0}$^{\rm T}$ & 96.0 & 14.0$^{\rm T}$ & 78.33 & \textendash{} & \textendash{} & \underline{20.0} & \textbf{54.2} \\
 & PRISM-MPPI (MLP)~\cite{wang2026prism} & WA & 18.55 & 86.0 & 60.0 & 76.0 & \underline{78.0}$^{\rm W}$ & 82.0 & \textbf{80.0} & 77.00 & \textendash{} & \textendash{} & 2,584.3 & 931.0 \\
\rowcolor{orange!5}
\cellcolor{white}\multirow{-16}{*}{\rotatebox{90}{Official-50}} & \textbf{\paper{} {\footnotesize (Ours)}} & WA & 11.81 & \shortstack{92.0\\\wamnegpp{2.0}} & \shortstack{\underline{98.0}\\\wampospp{20.0}} & \shortstack{\underline{98.0}\\\wampospp{30.0}} & \shortstack{\textbf{80.0}\\\wampospp{8.0}} & \shortstack{\textbf{100.0}\\\wampospp{14.0}} & \shortstack{\underline{74.0}\\\wampospp{50.0}} & \shortstack{\textbf{90.33}\\\wampospp{20.0}} & 5.2 & \shortstack{\textbf{1.39}\\\wamratio{43.3}} & \shortstack{\textbf{13.5}\\\wamratio{572}} & \underline{411.1} \\
\bottomrule
\end{tabular}}
\vspace{-5pt}
\end{table*}

\begin{figure*}[t!]
    \centering
    \includegraphics[width=\textwidth]{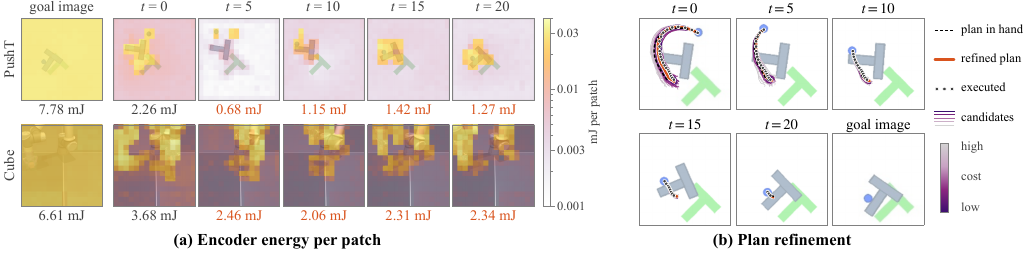}
    \vspace{-20pt}
    \caption{\textbf{Where \paper{} spends computation. (a)} Modelled encoder energy per patch along a PushT and a Cube episode. \textbf{(b)} Planning calls of the same PushT episode.}
    \label{fig:analysis_1}
    \vspace{-12pt}
\end{figure*}

\begin{table*}[t!]
\centering
\small
\caption{\textbf{Delayed visual feedback and module ablation on Dev-500.} Success in \%, costs as per-episode means over the four LeWM tasks.}
\vspace{-7pt}
\label{tab:wam_delay_ablation}
\def\wamTabA{%
\setlength{\tabcolsep}{4pt}%
\renewcommand{\arraystretch}{1.16}%
\begin{tabular}{l*{6}{c}}
\toprule
\multirow{2}{*}{\textbf{Method}} & \multicolumn{3}{c}{\textbf{PushT}} & \multicolumn{3}{c}{\textbf{Reacher}} \\
\cmidrule(lr){2-4}\cmidrule(l){5-7}
& $D{=}0$ & $D{=}5$ & $D{=}10$ & $D{=}0$ & $D{=}5$ & $D{=}10$ \\
\midrule
\wamtop Spiking decoder (DP) & 91.8 & 27.8 & 9.6 & 100.0 & 76.4 & 50.0 \\[\wampad]
\wamtop ANN decoder (DP) & 94.0 & 22.4 & 9.4 & 100.0 & 79.6 & 50.8 \\[\wampad]
\wamtop Stale-latent planning & 95.4 & 57.4 & 42.4 & 99.2 & 84.4 & 58.0 \\[\wampad]
\rowcolor{orange!5}
\wamtop \textbf{\paper{} {\footnotesize (Ours)}} & 95.4 & \shortstack{\textbf{93.4}\\\wampospp{65.6}} & \shortstack{\textbf{92.8}\\\wampospp{83.2}} & 99.2 & \shortstack{\textbf{96.0}\\\wampospp{16.4}} & \shortstack{\textbf{93.6}\\\wampospp{42.8}} \\[\wampad]
\midrule
\wamtop Same loop, LeWM predictor & \textendash{} & 92.4 & 90.4 & \textendash{} & 97.0 & 93.8 \\[\wampad]
\bottomrule
\end{tabular}}%
\def\wamTabB{%
\setlength{\tabcolsep}{5pt}%
\renewcommand{\arraystretch}{1.16}%
\begin{tabular}{ccc*{5}{c}*{2}{c}}
\toprule
\multicolumn{3}{c}{\textbf{Modules}} & \multicolumn{5}{c}{\textbf{Success (\%) $\uparrow$}} & \multicolumn{2}{c}{\textbf{Cost per Episode}} \\
\cmidrule(r){1-3}\cmidrule(lr){4-8}\cmidrule(l){9-10}
\textbf{SSP} & \textbf{SFIM} & \textbf{BSHP} & \textbf{PushT} & \textbf{TwoRoom} & \textbf{Reacher} & \textbf{Cube} & \textbf{Mean}
& \shortstack{\textbf{Trans.}\\\textbf{($\times10^3$) $\downarrow$}} & \shortstack{\textbf{Energy}\\\textbf{(mJ) $\downarrow$}} \\
\midrule
\rowcolor{orange!5}
\wamyes & \wamyes & \wamyes & \textbf{95.8} & \textbf{100.0} & \textbf{99.2} & 99.2 & \textbf{98.55} & 1.36 & \textbf{13.4} \\
\wamyes & \wamno & \wamno & 83.4 & 84.8 & 81.2 & 68.8 & 79.55\,\wamnegpp{19.0} & 60.53\,\wamrationeg{44.4} & 7,792.9\,\wamrationeg{583.3} \\
\wamno & \wamyes & \wamno & \textbf{95.8} & \textbf{100.0} & 82.4 & 98.0 & 94.05\,\wamnegpp{4.5} & 52.27\,\wamrationeg{38.3} & 75.6\,\wamrationeg{5.7} \\
\wamno & \wamno & \wamyes & 50.2 & 33.8 & 85.6 & 54.0 & 55.90\,\wamnegpp{42.7} & 2.20\,\wamrationeg{1.6} & 309.3\,\wamrationeg{23.2} \\
\midrule
\wamyes & \wamyes & \wamno & 95.6 & \textbf{100.0} & 84.2 & 97.6 & 94.35\,\wamnegpp{4.2} & 52.76\,\wamrationeg{38.7} & 68.4\,\wamrationeg{5.1} \\
\wamno & \wamyes & \wamyes & 95.2 & \textbf{100.0} & \textbf{99.2} & \textbf{99.6} & 98.50\,\wamnegpp{0.1} & 1.35\,{\scriptsize(1.0$\times$)} & 41.6\,\wamrationeg{3.1} \\
\wamyes & \wamno & \wamyes & 48.6 & 34.4 & 86.0 & 54.2 & 55.80\,\wamnegpp{42.8} & 2.20\,\wamrationeg{1.6} & 260.1\,\wamrationeg{19.5} \\
\bottomrule
\end{tabular}}%
\setlength{\wampad}{0pt}\sbox{\wamboxA}{\wamTabA}%
\setlength{\wamHzero}{\dimexpr\ht\wamboxA+\dp\wamboxA\relax}%
\setlength{\wampad}{1pt}\sbox{\wamboxA}{\wamTabA}%
\setlength{\wamHslope}{\dimexpr\ht\wamboxA+\dp\wamboxA-\wamHzero\relax}%
\sbox{\wamboxB}{\wamTabB}%
\setlength{\wampad}{\dimexpr 1pt*(\ht\wamboxB+\dp\wamboxB-\wamHzero)/\wamHslope\relax}%
\ifdim\wampad<0pt\setlength{\wampad}{0pt}\fi
\sbox{\wamboxA}{\wamTabA}%
\setlength{\wamWA}{\dimexpr\wd\wamboxA*\dimexpr0.98\textwidth\relax/(\wd\wamboxA+\wd\wamboxB)\relax}%
\setlength{\wamWB}{\dimexpr0.98\textwidth-\wamWA\relax}%
\begin{subtable}[t]{\wamWA}
\centering
\caption{Control under delayed visual feedback}
\label{tab:wam_delay}
\resizebox{\linewidth}{!}{\usebox{\wamboxA}}
\end{subtable}%
\hfill
\begin{subtable}[t]{\wamWB}
\centering
\caption{Module ablation}
\label{tab:wam_ablation}
\resizebox{\linewidth}{!}{\usebox{\wamboxB}}
\end{subtable}
\vspace{-3pt}
\end{table*}

\begin{figure*}[t!]
    \centering
    \includegraphics[width=\textwidth]{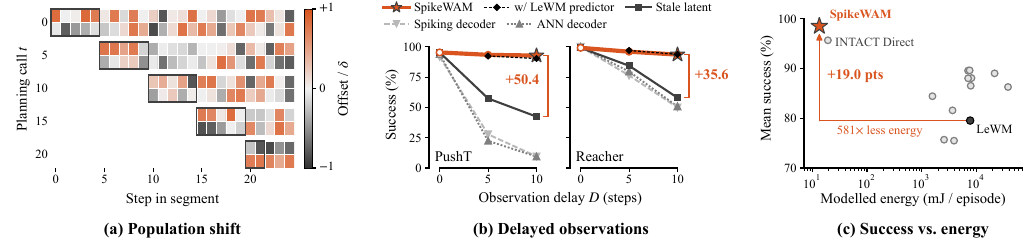}
    \vspace{-20pt}
    \caption{\textbf{Analysis of \paper{}. (a)} SPS population offset at each planning call. \textbf{(b)} Success under delayed observations. \textbf{(c)} Mean success on the four LeWM tasks against modelled energy on Dev-500.}
    \label{fig:analysis_2}
    \vspace{-14pt}
\end{figure*}

\noindent\textbf{Continuous control.}
On Dev-500, \paper{} leads both PushT (95.8\%) and Reacher (99.2\%), 10.0 and 18.8 points above LeWM (\cref{tab:wam_main}, \cref{fig:qualitative}).
No baseline of either type reaches 90\% on both. The best world-model planner on PushT, SA+IDM (93.8\%), stays at 81.6\% on Reacher, and the best world-action baseline, INTACT Direct, reaches 98.8\% on Reacher but 86.4\% on PushT.

\noindent\textbf{Manipulation.}
World-action models lead on Cube, where INTACT Direct (100.0\%) and \paper{} (99.2\%) take the top two places on Dev-500 and no world-model planner exceeds 91.0\%.
Scene is harder for most methods. \paper{} (69.8\%) is one point below INTACT Direct but leads LeWM by 5.0 points, and by 8.3 points (95\% CI $[1.7,14.9]$) on the 302 states whose goal differs from the start~\cite{survey260930264}.

\noindent\textbf{Navigation.}
World-model planners nearly solve TwoRoom, where six of them exceed 96\% on Dev-500 and \paper{} reaches 100.0\%.
On PointMaze-Large they reach at most 66.4\%, and the two best results come from world-action models: PRISM-MPPI (81.4\%) and \paper{} (80.8\%, 53.8 points above LeWM).
Neither WA baseline is strong on both: INTACT Direct drops to 11.2\% on PointMaze-Large, and PRISM-MPPI solves 82.2\% of TwoRoom.

\noindent\textbf{Overall success and cost.}
\paper{} has the highest six-task mean in both panels (90.80\% and 90.33\%), 22.5 and 20.0 points above LeWM.
World-model planners stay competitive on PushT and TwoRoom but trail the best world-action model on Cube and the long-horizon maze, suggesting that learned action generation helps most where search is hardest.
On the four LeWM tasks, \paper{} encodes about twice as many frames as LeWM yet needs 44$\times$ fewer imagined transitions and 581$\times$ less modelled energy, since each call scores 100 candidates instead of 9,000 (\cref{fig:analysis_1}b).
It is also faster on the GPU (411.1 vs.\ 530.2\,ms), and only INTACT Direct also stays below 100\,mJ (\cref{fig:analysis_2}c).

\noindent\textbf{Where the computation goes.}
The sigma-delta encoder accounts for most of the modelled energy (11.8 of 13.4\,mJ per episode).
\Cref{fig:analysis_1}(a) overlays this energy per patch (log scale) on the frames of one PushT and one Cube episode, with frame totals below.
The goal image starts the stream from rest and costs about as much as a dense pass (7.81\,mJ). Later frames reuse the carried state, so their energy concentrates where the agent and the object moved.
Frames at later planning calls (orange totals) cost 0.68 to 1.42\,mJ on PushT and 2.06 to 2.46\,mJ on Cube. Per-task means span 0.52 to 1.91\,mJ, 4 to 15$\times$ below a dense frame.
Planning adds 1.6\,mJ.
In \cref{fig:analysis_1}(b), the candidates of the same PushT episode, drawn darker for lower predicted cost, stay close to the plan in hand (dashed), the refined plan is orange, and dots mark the executed path.
Each call refines only the unexecuted steps, as the population offsets in \cref{fig:analysis_2}(a) show. Rows there are planning calls and columns the remaining steps, with one cell per action dimension in units of the search radius $\delta$, and boxes mark the steps executed next.

\begin{tcolorbox}[colback=green!5, colframe=green!5, boxrule=0pt, arc=1pt, left=3pt, right=3pt, top=2pt, bottom=2pt, width=\linewidth]
\textbf{[A-1]} \paper{} exceeds LeWM by 20.0 to 22.5 points in six-task mean success with 572 to 581$\times$ less energy, and leads INTACT Direct with about 30\% less.
\end{tcolorbox}

\noindent\textbf{Control under delayed feedback.}
We delay observations by $D$ steps on PushT and Reacher while the goal stays current (\cref{tab:wam_delay}, \cref{fig:analysis_2}(b)). Its $D=0$ results (hollow markers) come from an earlier run of the same loop.
Per-step decoders (direct policies, DP) act on the delayed image. \paper{} instead advances the received latent through its world model with the actions executed since, and a stale-latent variant skips this step.
At $D=10$, \paper{} keeps 92.8\% and 93.6\% success, whereas the decoders fall to at most 9.6\% and 50.8\% (annotations in \cref{tab:wam_delay} give its gains over the better decoder).
Stale-latent planning trails \paper{} by 50.4 and 35.6 points (brackets in \cref{fig:analysis_2}b), which indicates that the robustness comes from prediction and not from replanning alone.
The last row of \cref{tab:wam_delay} and the black dashed line in \cref{fig:analysis_2}(b) replace the spiking world model with LeWM's 11.74M-parameter predictor in the same loop. The 3.95M-parameter spiking model leads it by up to 2.4 points on PushT and trails it by at most 1.0 point on Reacher.

\vspace{-3pt}
\begin{tcolorbox}[colback=green!5, colframe=green!5, boxrule=0pt, arc=1pt, left=3pt, right=3pt, top=2pt, bottom=2pt, width=\linewidth]
\textbf{[A-2]} Yes. Under a ten-step delay, prediction keeps \paper{} above 92\% success, while per-step decoders fall to at most 50.8\%.
\end{tcolorbox}

\vspace{-6pt}
\subsection{Ablation Studies and Analyses}
\label{sec:ablation}

\noindent\textbf{Contribution of each module.}
In this section, we remove the three modules of \cref{fig:architecture} one at a time and in pairs (\cref{tab:wam_ablation}). Annotations there are relative to the full \paper{}.
To keep every row a complete controller, we replace each module with its LeWM counterpart: a full-precision encoder for Stateful Sparse Perception (SSP), a zero initial plan with candidates scored by LeWM's ANN predictor for Spiking Forward-Inverse Models (SFIM), and open-loop CEM at $t=0$ and $t=25$ (300 candidates, 30 iterations) for Budgeted Shrinking-Horizon Planning (BSHP).

\noindent\textit{\textbf{1) SFIM drives success}.}
Three pairs of rows differ only in SFIM, and adding it raises mean success in every pair, by 14.8 points over SSP alone and by 42.6 and 42.8 points when BSHP is present.
SFIM also cuts energy from 7,792.9 to 68.4\,mJ on top of SSP by replacing the ANN rollouts.

\noindent\textit{\textbf{2) BSHP needs a good proposal}.}
Added to SFIM, BSHP raises mean success from 94.05\% to 98.50\%, mostly through Reacher (82.4\% to 99.2\%), and cuts imagined transitions from $52.27\times10^3$ to $1.35\times10^3$ per episode.
Without the learned proposal, it searches from a zero plan within the same budget and reaches 55.90\%, well below the 79.55\% that SSP alone reaches with the full CEM search.

\noindent\textit{\textbf{3) SSP pays for the extra feedback}.}
Replanning every five steps more than doubles the frames encoded per episode.
Adding SSP to SFIM and BSHP then lowers energy from 41.6 to 13.4\,mJ at nearly unchanged success (98.50\% versus 98.55\%). Without BSHP it saves only 7.2\,mJ.

\vspace{-3pt}
\begin{tcolorbox}[colback=green!5, colframe=green!5, boxrule=0pt, arc=1pt, left=3pt, right=3pt, top=2pt, bottom=2pt, width=\linewidth]
\textbf{[A-3]} The proposed modules are complementary. SFIM supplies most of the success, BSHP adds frequent correction at a small search cost, and SSP keeps that feedback cheap. Removing any one raises energy by at least 3.1$\times$.
\end{tcolorbox}

\vspace{-13pt}
\section{Conclusion and Future Work}
\vspace{-4pt}
\label{sec:conclusion}
Inspired by biological sensorimotor control, we presented \paper{}, which carries perceptual and planning state across feedback steps instead of re-solving each step from scratch.
On six tasks, it exceeds LeWM in mean success with over an order of magnitude fewer imagined transitions and over two orders of magnitude less modelled energy, and it sustains control under a ten-step observation delay.

\noindent\textbf{Future work} will measure energy and latency on neuromorphic hardware and physical robots, and extend \paper{} to longer-horizon, language-specified tasks.

{\small
\bibliographystyle{ieeenat_fullname}
\bibliography{main,tables/main_comparison_refs}
}

\end{document}